\RequirePackage[dvipsnames]{xcolor}
\documentclass[journal,twoside,web]{ieeecolor}
\usepackage{tmi}
\usepackage{cite}
\usepackage{amsmath,amssymb,amsfonts}
\usepackage{graphicx}
\usepackage{textcomp}
\usepackage{booktabs}
\usepackage{colortbl}
\usepackage{multirow}
\usepackage{tabularx}
\usepackage{subcaption}
\usepackage{iftex}
\ifPDFTeX\else
  \usepackage{fontspec}
\fi

\usepackage[hidelinks]{hyperref}
\usepackage[capitalize]{cleveref}
\crefname{section}{Sec.}{Secs.}
\Crefname{section}{Section}{Sections}
\Crefname{table}{Table}{Tables}
\crefname{table}{Table}{Tables}  %
\hypersetup{pdftitle={BrainGraphFormer: Anatomy-Aware Image-to-Graph Prediction of Brain Connectivity from T1-weighted MRI},
  pdfauthor={Amir Aghdam, Nikolaos Mouchtouris, Kevin Hines, Mahdi Alizadeh},
  pdfsubject={IEEE Transactions on Medical Imaging},
  pdfkeywords={structural connectome, T1-weighted MRI, image-to-graph learning, evidential deep learning}}

\usepackage{etoolbox}
\makeatletter
\patchcmd{\@maketitle}
  {\sublargesize\sf\@author\centerline}
  {\sublargesize\sf\@author\par\centerline}
  {}{\PackageError{tmi-preview}{Author layout compatibility patch failed}{}}
\makeatother

\begin{document}
\bstctlcite{IEEEexample:BSTcontrol}
\title{BrainGraphFormer: Anatomy-Aware Image-to-Graph Prediction of Brain Connectivity from T1-weighted MRI}
\author{Amir Aghdam, Nikolaos Mouchtouris, Kevin Hines, Mahdi Alizadeh%
\thanks{This study was supported by the National Institutes of Health (NIH) under Grant 5R01NS134987.}%
\thanks{The authors are with the Department of Neurological Surgery, Thomas Jefferson University, Philadelphia, PA 19107 USA (e-mail: amir.aghdam@jefferson.edu; nikolaos.mouchtouris@jefferson.edu; kevin.hines@jefferson.edu; mahdi.alizadeh@jefferson.edu).}}
\maketitle

\begin{abstract}
The structural connectome (SC) is a graph of white-matter connections between atlas-defined brain regions.
It is altered across neurological and psychiatric disorders, making it a promising biomarker.
Diffusion MRI (dMRI) with tractography is the only non-invasive way to estimate the SC in vivo, yet dMRI is prone to motion and acquisition artifacts and often omitted from routine clinical protocols.
T1-weighted (T1w) MRI is acquired almost universally.
Connectome analysis therefore remains inaccessible to many clinical cohorts.
Existing approaches reconstruct diffusion signals or streamlines before forming a connectome, and none flags the connections that the image cannot resolve.
We propose T1w-to-SC prediction, the novel task of inferring an individual's SC from a single T1w image, and introduce BrainGraphFormer (BGF), an anatomy-aware image-to-graph transformer.
For each brain region, BGF assigns an atlas-derived query token that carries anatomical priors and restricts its attention to the region's territory.
A bilinear decoder predicts each connection from two region embeddings, and an evidential head estimates the uncertainty of every connection.
We evaluate BGF on 1,040 subjects of the publicly available Human Connectome Project with paired T1w and dMRI across three widely used atlases: Desikan--Killiany (84 regions), AAL3 (166), and Schaefer (400).
BGF outperforms matched baselines on all atlases, improving the across-subject correlation between predicted and tractography-derived edge weights by up to 93\%.
Its predicted connectomes correctly identify 84\% of held-out subjects on AAL3, whereas the strongest baseline identifies 3.8\%.
Withholding the most uncertain half of the edges reduces the error by 20.5\% without ground truth.
\end{abstract}

\begin{IEEEkeywords}
Diffusion MRI, evidential deep learning, image-to-graph learning, structural connectome, T1-weighted MRI, vision transformer.
\end{IEEEkeywords}

\section{Introduction}
\label{sec:intro}

\begin{figure}[t]
  \centering
  \includegraphics[width=\linewidth]{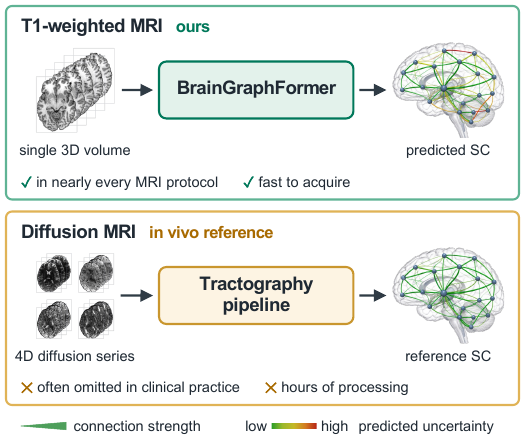}
  \caption{\textbf{T1w-to-SC prediction.}
  \emph{Top:} BrainGraphFormer (BGF) maps a single T1w volume to a weighted graph over atlas regions, with an uncertainty estimate on every edge.
  \emph{Bottom:} diffusion MRI with tractography, the only non-invasive method for mapping the SC in vivo and the reference wherever it is available.}
  \label{fig:teaser}
\end{figure}

The human brain is organized as a network of regions linked by white-matter pathways.
The structural connectome (SC) represents this organization as a weighted graph, whose nodes are regions of interest defined by a brain atlas~\cite{eickhoff2018imaging,desikan2006automated,fischl2002whole,rolls2020automated,schaefer2018local} and whose edges, the connections between pairs of regions, are weighted by streamline-based connectivity~\cite{sotiropoulos2019connectomes}.
Network analysis of the SC has become a standard approach in neuroscience.
Alterations of the SC accompany a broad range of neurological and psychiatric disorders~\cite{vandenheuvel2019crossdisorder}.
In neurodegenerative disease, network spread models, in which pathological proteins and atrophy propagate along SC connections, explain the progression of disease~\cite{raj2012network,vogel2020tau}, and SC topology changes systematically across the lifespan~\cite{zhao2015lifespan}.
The individual SC is therefore a promising source of biomarkers for disease detection, progression, and severity.

Diffusion MRI (dMRI) combined with tractography is currently the only non-invasive method for mapping the SC in vivo~\cite{jeurissen2019diffusion}.
Tractography is itself an imperfect estimator: comparisons with tracer data reveal both spurious and missed connections~\cite{thomas2014anatomical,maierhein2017challenge}.
A more immediate limitation, however, is availability.
Many routine clinical protocols omit dMRI, and its acquisition varies across sites and scanners~\cite{tax2019harmonisation}.
In a survey of 193 European dementia centres, every centre acquired T1-weighted (T1w) images, whereas only about one in eight acquired diffusion imaging, with scan time cited as the most common reason~\cite{vernooij2019dementia}.
Even when dMRI is acquired, head motion can bias the resulting connectivity estimates~\cite{baum2018motion}.
As a result, many clinical cohorts and research archives lack the data that SC analysis requires.

T1w imaging, in contrast, anchors nearly every brain MRI protocol, and large initiatives have pooled T1w scans from more than one hundred studies~\cite{bethlehem2022braincharts}.
Brain morphology and white-matter connectivity are also related: morphometric covariation between regions partly coincides with diffusion-derived connections~\cite{gong2012convergence}.
This asymmetry in availability, together with the partial link between anatomy and connectivity, raises the question of \emph{whether an individual's SC can be inferred from a T1w image alone}.
We refer to this task as \emph{T1w-to-SC prediction} (\cref{fig:teaser}).
Such a predictor would extend connectome analysis to cohorts in which dMRI was never acquired or cannot be used.
Where dMRI is available, tractography remains the reference.

Existing approaches are inadequate for T1w-to-SC prediction.
The closest line of work infers tractography from a T1w image, propagating or sampling streamlines and aggregating them into a connectome after tracking~\cite{cai2024tractography,tan2025atm}.
This formulation has two limitations.
First, the training objective targets local fiber orientations or streamline geometry, so the connectivity between regions is never optimized directly.
Second, small orientation errors can accumulate along each propagated streamline.
Because a connection is determined by the regions in which a streamline terminates, these local errors translate into errors in connectivity.
Cross-modal models, which map one brain network to another, still require a connectome or a dMRI acquisition at test time~\cite{sarwar2021sfcoupling,isallari2021agsrnet,bessadok2021multigraph}.
The evaluation of predicted connectomes raises a further concern.
Prior work commonly scores predicted connectomes by the correlation between the predicted and reference matrices of each subject.
Because the SC is largely shared across individuals, a population-average connectome already scores highly under this criterion (\cref{sec:results}).
A model can therefore score well while capturing no individual differences.
Moreover, no existing approach estimates the uncertainty of individual predicted connections.
Deep networks are often overconfident, even when their outputs are wrong~\cite{mehrtash2020confidence}, and a prediction without a measure of uncertainty cannot safely inform a clinical decision~\cite{kompa2021second}.
We therefore argue that \emph{the SC is a graph over predefined anatomical regions and should be predicted as one: directly, at the level of its edges, and with an estimate of the uncertainty of each edge.}

Predicting the individual SC from a T1w image raises four challenges that generic image-to-graph models do not address.
\begin{itemize}
  \item \textbf{C1: Population dominance.}
  The SC is largely shared across individuals, and inter-subject variation is small relative to this common structure.
  A regression objective can therefore collapse toward the population mean, reaching a low error while leaving individual differences unlearned.
  \item \textbf{C2: Predefined anatomical nodes.}
  An atlas fixes the nodes of the SC, and each node corresponds to the same anatomical region in every subject.
  Image-to-graph transformers, in contrast, discover nodes through anonymous learned queries~\cite{carion2020detr,shit2022relationformer}.
  Such a model neither knows which region each query represents nor where in the image to look for its evidence.
  \item \textbf{C3: Region-specific evidence.}
  The strength of a connection depends on the morphology of the two regions it links.
  Unrestricted attention pools evidence from the entire brain, which dilutes the signal of small regions at fine parcellations.
  \item \textbf{C4: Partial observability.}
  A T1w image carries only part of the information that determines the SC~\cite{gong2012convergence}, and, as noted above, the tractography targets are themselves noisy.
  A point estimate conceals both limits and reports uncertain connections with the same confidence as well-determined ones.
\end{itemize}

To address these challenges, we propose BrainGraphFormer (BGF), an anatomy-aware transformer that maps a single T1w image directly to the individual SC, with an uncertainty estimate on every edge.
A frozen 3D foundation model, pretrained with self-supervision on large-scale medical volumes, supplies the visual features~\cite{xu2025medical3d}, and BGF is compatible with other 3D encoders~\cite{chen2019med3d,cox2024brainsegfounder,tak2026brainmri}.
\textbf{Anatomical region queries} assign one persistent query token to each atlas region and encode its identity, hemisphere, centroid, and volume (C2).
\textbf{Atlas-masked cross-attention} restricts each region query to the image tokens within that region's territory in the subject's registered atlas, while the queries exchange information freely through self-attention (C3).
A bilinear decoder then scores every pair of region embeddings, which yields a symmetric graph by construction.
An \textbf{evidential uncertainty head}~\cite{amini2020evidential} propagates node-level uncertainty to every edge and produces an uncertainty score for each edge; we examine its parameterized aleatoric and epistemic components and test whether the total uncertainty ranks errors for selective prediction (C4).
Finally, an \textbf{edge-population objective} aligns the predictions of each edge with the ground truth across subjects and preserves inter-subject variance (C1).

Our main contributions are as follows.
\begin{enumerate}
  \item \textbf{Task.} We formulate T1w-to-SC prediction as the direct regression of an individual weighted SC from a single T1w image. To the best of our knowledge, this is the first method to predict the individual SC as a graph from a T1w image alone with per-edge uncertainty.
  \item \textbf{Model.} We propose BGF, an anatomy-aware image-to-graph transformer that combines anatomical region queries, atlas-masked cross-attention, and a bilinear edge decoder, trained with an edge-population objective that preserves inter-subject variation, and an evidential head whose per-edge uncertainty enables abstention that reduces prediction error without access to ground truth.
  \item \textbf{Benchmark.} We establish a benchmark on the Human Connectome Project with three atlases of increasing granularity (84 to 400 regions), matched baselines, and metrics that target individual differences, and we evaluate prediction accuracy, subject identifiability, network topology, and uncertainty. The code and evaluation protocol will be released upon acceptance.
\end{enumerate}

\section{Related Work}
\label{sec:related}

\begin{figure*}[t]
  \centering
  \includegraphics[width=\linewidth]{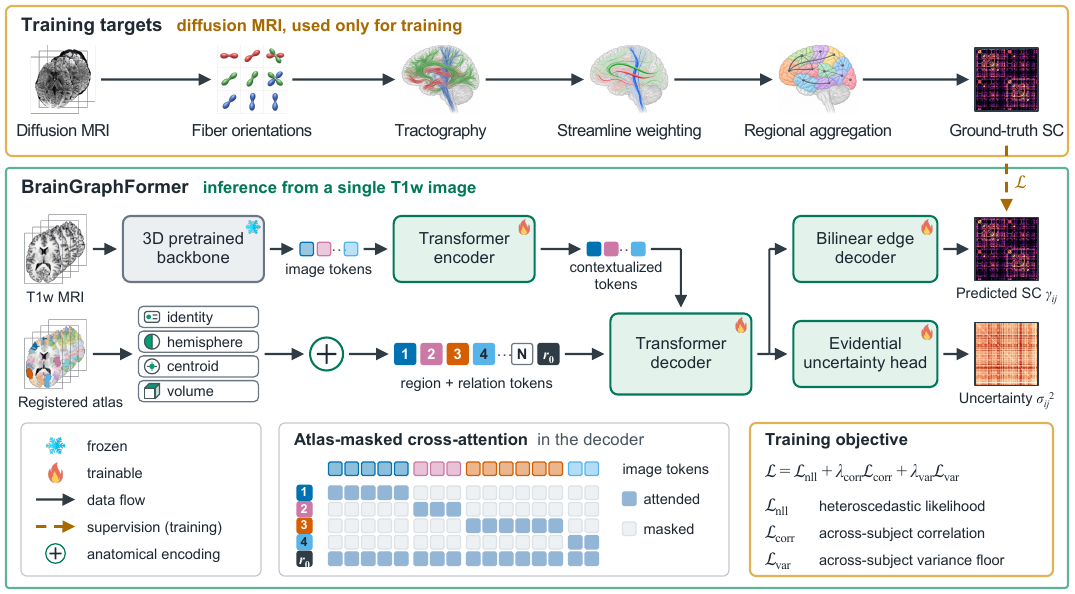}
  \caption{\textbf{Overview of BrainGraphFormer (BGF).}
  \emph{Top:} ground-truth connectomes are reconstructed from diffusion MRI by fiber-orientation estimation, tractography, and streamline weighting, then aggregated over the atlas regions; this branch supervises training only.
  \emph{Bottom:} a frozen, pretrained 3D backbone converts a single T1w image into visual tokens, which a transformer encoder contextualizes.
  The anatomical positional encoding embeds the identity, hemisphere, centroid, and volume of each region in the registered atlas into one query per region, complemented by a global relation token.
  In the decoder, the queries attend to one another without restriction, whereas atlas-masked cross-attention confines each query to the visual tokens of its region and lets the relation token attend to all of them (inset).
  A bilinear edge decoder scores every pair of regions, and the evidential uncertainty head propagates node-level variances to each edge.}
  \label{fig:method}
\end{figure*}

\subsection{Cross-Modal Prediction of Brain Connectivity}
\label{sec:rw-connectome}
Several lines of work infer connectivity-related quantities from modalities other than diffusion MRI.
Generative models synthesize diffusion-weighted images (DWIs) from structural scans, most recently multi-shell DWIs from T1w and T2w images~\cite{zhu2026qmmtn}, but the synthesized DWIs must still undergo tractography to yield a connectome.
T1w-conditioned tractography models propagate or sample streamlines~\cite{cai2024tractography,tan2025atm} and obtain the connectome only after aggregating them over an atlas.
Graph-translation networks map one brain network to another across modalities or resolutions~\cite{sarwar2021sfcoupling,isallari2021agsrnet,bessadok2021multigraph}, and therefore require a connectome at test time.
BGF differs from these approaches by regressing the weighted SC directly from a single T1w image, with an uncertainty estimate for every edge.

\subsection{Image-to-Graph Learning and Structured Attention}
\label{sec:rw-img2graph}
Image-to-graph methods detect objects before classifying their relations~\cite{lu2016visual} or decode nodes and edges jointly with transformer set predictors~\cite{carion2020detr,shit2022relationformer}; both must discover an unknown node set through anonymous queries and output a sparse set of relations.
When the nodes are known, edges can instead be scored from pairs of node embeddings~\cite{kipf2016vgae,yang2015distmult}.
Outside graph prediction, priors have been built into transformer attention~\cite{dosovitskiy2021vit} itself, confining it to predicted masks~\cite{cheng2022mask2former} or, in medical imaging, guiding it with attention gates~\cite{schlemper2019attention}, shape constraints~\cite{oktay2018acnn}, or anatomy-guided attention~\cite{sun2020anatomical}.
BGF unites these strands in a new formulation for image-to-graph learning: queries bound to a predefined node set, cross-attention confined to each node's known spatial support rather than a predicted mask, and a bilinear decoder that outputs a complete weighted graph with per-edge uncertainty.
It applies to tasks where the nodes of a target graph are fixed in advance.

\subsection{Uncertainty-Aware Regression}
\label{sec:rw-uncertainty}
Uncertainty in deep regression is commonly decomposed into aleatoric noise and epistemic model uncertainty~\cite{kendall2017uncertainties}.
Heteroscedastic networks predict an input-dependent variance~\cite{nix1994heteroscedastic}, ensembles estimate epistemic uncertainty from multiple models~\cite{lakshminarayanan2017ensembles}, and evidential learning estimates uncertainty in a single forward pass by predicting the parameters of a higher-order distribution, which in regression yields both components~\cite{amini2020evidential}.
BGF adopts evidential regression for connectome prediction: it propagates node-level evidential uncertainty through its bilinear decoder to assign a variance to every predicted edge, enabling edge-level abstention.

\section{Method}
\label{sec:method}

BrainGraphFormer (BGF) is an anatomy-aware image-to-graph transformer that maps a single T1w image to an individual SC with an uncertainty for every edge (\cref{fig:method}).

\subsection{Problem Formulation}
\label{sec:problem}
A brain atlas partitions the brain into $N$ anatomically defined regions~\cite{eickhoff2018imaging,desikan2006automated,fischl2002whole,rolls2020automated,schaefer2018local}, which form the node set $\mathcal{V}=\{1,\dots,N\}$ of the SC.
For each subject, tractography assigns every pair of regions $(i,j)$ a non-negative edge weight $g_{ij}$ (\cref{sec:data}).
Because edge weights span several orders of magnitude, we standardize each edge with training-set statistics as in \cref{eq:standardize},
\begin{equation}
  y_{ij} \;=\; \frac{g_{ij}-\bar{g}_{ij}}{\bar{\sigma}_{ij}},
  \label{eq:standardize}
\end{equation}
where $\bar{g}_{ij}$ and $\bar{\sigma}_{ij}$ are the mean and standard deviation of $g_{ij}$ over the training subjects.
The SC of a subject is then the weighted undirected graph in \cref{eq:graph},
\begin{equation}
  \begin{gathered}
    G=(\mathcal{V},\mathbf{A}),\qquad \mathbf{A}\in\mathbb{R}^{N\times N},\\
    A_{ij}=A_{ji}=y_{ij},\qquad A_{ii}=0,
  \end{gathered}
  \label{eq:graph}
\end{equation}
with $E=N(N-1)/2$ distinct edges.

Let $\mathcal{X}\subset\mathbb{R}^{H\times W\times D}$ denote the space of T1w volumes and $\mathcal{G}$ the space of weighted graphs on $\mathcal{V}$.
T1w-to-SC prediction learns the parametric mapping in \cref{eq:task},
\begin{equation}
  f_\theta:\ \mathcal{X}\to\mathcal{G}\times\mathbb{R}_{>0}^{E},\qquad
  f_\theta(x)=\big(\hat{G},\,\{\sigma_{ij}^2\}_{i<j}\big),
  \label{eq:task}
\end{equation}
which assigns to a single image $x$ an estimate $\hat{G}$ of the subject's SC and a variance $\sigma_{ij}^2$ that quantifies the uncertainty of each edge.
At inference, predicted weights are returned to the original scale by inverting \cref{eq:standardize}, and negative values are set to zero.

\subsection{Visual Feature Extraction}
\label{sec:visual}
A frozen 3D vision transformer $\Phi$, pretrained with self-supervision on large-scale medical volumes~\cite{xu2025medical3d}, converts the image into $M$ visual tokens on a regular 3D grid (\cref{eq:backbone}),
\begin{equation}
  \{\mathbf{f}_m\}_{m=1}^{M} \;=\; \Phi(x), \qquad \mathbf{f}_m\in\mathbb{R}^{C},
  \label{eq:backbone}
\end{equation}
where $C$ is the embedding dimension of the backbone.
Freezing $\Phi$ exploits representations learned from large unlabeled datasets without training a 3D encoder on a limited cohort, and any encoder that produces grid-aligned tokens can serve as $\Phi$ (\cref{sec:backbone}).

\subsection{Anatomy-Aware Transformer}
\label{sec:transformer}
The core of BGF is an encoder--decoder transformer of embedding dimension $d$.
Its encoder contextualizes the visual tokens (\cref{sec:tokens}), and its decoder refines anatomical region queries (\cref{sec:region}) through atlas-masked cross-attention (\cref{sec:mask}) before a bilinear edge decoder forms the graph (\cref{sec:edge}).

\subsubsection{Visual Token Encoding}
\label{sec:tokens}
Each visual token is projected to dimension $d$ by $\mathbf{W}_{\mathrm{proj}}\in\mathbb{R}^{d\times C}$ and receives a positional encoding $\boldsymbol{\pi}^{\mathrm{vis}}_m$, formed by concatenating sinusoidal encodings~\cite{vaswani2017attention} of its three grid coordinates.
A pre-norm transformer encoder $T_{\mathrm{enc}}$ then contextualizes the tokens (\cref{eq:enc}),
\begin{equation}
  \{\mathbf{h}_m\}_{m=1}^{M} \;=\; T_{\mathrm{enc}}\!\big(\{\mathbf{W}_{\mathrm{proj}}\mathbf{f}_m+\boldsymbol{\pi}^{\mathrm{vis}}_m\}_{m=1}^{M}\big),
  \label{eq:enc}
\end{equation}
where $\mathbf{h}_m\in\mathbb{R}^{d}$ is the image evidence available to the decoder.

\subsubsection{Anatomical Region Queries}
\label{sec:region}
Set-prediction decoders use anonymous learned queries, each of which must infer from the image which entity it represents.
In T1w-to-SC prediction, the nodes are known in advance (C2).
BGF therefore binds one query to each atlas region and supplies its anatomy through the anatomical positional encoding in \cref{eq:regionpe},
\begin{equation}
  \boldsymbol{\pi}^{\mathrm{reg}}_i \;=\; \mathbf{W}_{\pi}\big[\,\operatorname{emb}(\kappa_i)\,\|\,\operatorname{emb}(\zeta_i)\,\|\,\phi(\mathbf{c}_i)\,\|\,\phi(\mathrm{vol}_i)\,\big].
  \label{eq:regionpe}
\end{equation}
Here, $\kappa_i$ is the anatomical identity of region $i$, $\zeta_i\in\{\text{left},\text{right},\text{midline}\}$ its hemisphere, and $\mathbf{c}_i\in\mathbb{R}^{3}$ and $\mathrm{vol}_i$ its centroid and volume in the subject's registered atlas.
The operator $\operatorname{emb}(\cdot)$ is a learned embedding table, $\phi(\cdot)$ maps each coordinate to sinusoids at geometrically spaced frequencies, $\|$ denotes concatenation, and $\mathbf{W}_{\pi}$ projects to dimension $d$.
Because identity and hemisphere are embedded separately, bilateral homologues share one identity embedding, which pools anatomical information across hemispheres while the remaining fields retain lateralization.

Each query is initialized by combining its anatomical encoding with the image evidence inside its region (\cref{eq:regioninit}),
\begin{equation}
  \mathbf{r}_i \;=\; \boldsymbol{\pi}^{\mathrm{reg}}_i \;+\; \frac{1}{|\Omega_i|}\sum_{m\in\Omega_i}\mathbf{h}_m ,\qquad i=1,\dots,N,
  \label{eq:regioninit}
\end{equation}
where $\Omega_i\subseteq\{1,\dots,M\}$ is the set of grid cells occupied by region $i$ in the registered atlas, dilated by one cell to include its boundary.
A global relation token $\mathbf{r}_0$, not bound to any region~\cite{shit2022relationformer}, conditions the edge decoder on subject-level information.

\subsubsection{Atlas-Masked Cross-Attention}
\label{sec:mask}
An edge depends on the morphology of the two regions it links, and unrestricted attention would dilute the evidence of small regions (C3).
The decoder $T_{\mathrm{dec}}$ therefore applies full self-attention among $\{\mathbf{r}_0,\dots,\mathbf{r}_N\}$ but masks their cross-attention to the visual tokens.
With $\mathbf{q}_i=\mathbf{W}_Q\mathbf{r}_i$ and $\mathbf{k}_m=\mathbf{W}_K\mathbf{h}_m$, the cross-attention output of query $i$ is given by \cref{eq:mask},
\begin{equation}
  \begin{aligned}
    \tilde{\mathbf{r}}_i &\;=\; \sum_{m=1}^{M} \alpha_{i,m}\,\mathbf{W}_{V}\mathbf{h}_m , \\
    \alpha_{i,m} &\;=\;
    \begin{cases}
      \dfrac{\exp\!\big(\mathbf{q}_i^{\top}\mathbf{k}_m/\sqrt{d_k}\big)}{\sum_{m'\in\Omega_i}\exp\!\big(\mathbf{q}_i^{\top}\mathbf{k}_{m'}/\sqrt{d_k}\big)}, & m\in\Omega_i, \\[10pt]
      0, & \text{otherwise},
    \end{cases}
  \end{aligned}
  \label{eq:mask}
\end{equation}
where $\mathbf{W}_Q$, $\mathbf{W}_K$, and $\mathbf{W}_V$ are learned projections and $d_k$ is the key dimension per head.
Each region thus reads image evidence only from its own territory, whereas the relation token attends to the entire image ($\Omega_0=\{1,\dots,M\}$).
Applying \cref{eq:mask} in every decoder layer yields the region embeddings in \cref{eq:decode},
\begin{equation}
  \{\mathbf{z}_i\}_{i=0}^{N} \;=\; T_{\mathrm{dec}}\!\big(\{\mathbf{r}_i\}_{i=0}^{N};\,\{\mathbf{h}_m\}_{m=1}^{M}\big),
  \label{eq:decode}
\end{equation}
where $\mathbf{z}_i\in\mathbb{R}^{d}$ combines the evidence of region $i$ with context from all other regions, and $\mathbf{z}_0$ is the updated relation token.

\subsubsection{Bilinear Edge Decoder}
\label{sec:edge}
BGF models each edge as an interaction between the embeddings of its two endpoints, so that every region embedding is shared by all of its edges~\cite{kipf2016vgae,yang2015distmult}.
Each $\mathbf{z}_i$ is first mapped by a multilayer perceptron $\psi$ and layer normalization (\cref{eq:proj}),
\begin{equation}
  \mathbf{e}_i \;=\; \operatorname{LN}\!\big(\psi(\mathbf{z}_i)\big) \in \mathbb{R}^{d} .
  \label{eq:proj}
\end{equation}
The relation token $\mathbf{z}_0$ is decoded into a non-negative diagonal metric $\mathbf{s}\in\mathbb{R}^{d}$, initialized at $\mathbf{s}\approx\mathbf{1}$, and the predicted standardized weight of edge $(i,j)$ is the bilinear form in \cref{eq:edge},
\begin{equation}
  \gamma_{ij}\;=\;\frac{\tau}{\sqrt{d}}\;\mathbf{e}_i^{\top}\operatorname{diag}(\mathbf{s})\,\mathbf{e}_j\;+\;b ,
  \label{eq:edge}
\end{equation}
where $\tau$ and $b$ are learned scalars.
\Cref{eq:edge} is symmetric in $i$ and $j$, so the predicted graph is undirected by construction.

\subsection{Evidential Per-Edge Uncertainty}
\label{sec:uncertainty}
A T1w image determines the SC only partially, and the tractography targets are noisy (C4).
To expose both limits, an evidential uncertainty head~\cite{amini2020evidential} maps each region embedding $\mathbf{z}_i$ to the parameters $(\nu_i,\alpha_i,\beta_i)$ of a normal-inverse-gamma distribution, with $\nu_i>0$, $\alpha_i>1$, and $\beta_i>0$.
These parameters define the aleatoric variance $u^{\mathrm{a}}_i=\beta_i/(\alpha_i-1)$, the epistemic variance $u^{\mathrm{e}}_i=\beta_i/\big(\nu_i(\alpha_i-1)\big)$, and the total variance $u_i=u^{\mathrm{a}}_i+u^{\mathrm{e}}_i$ of region $i$.
Modeling each coordinate $l$ of $\mathbf{e}_i$ as an independent random variable with mean $e_{il}$ and variance $u_i$, the variance of \cref{eq:edge} is given by \cref{eq:edgevar},
\begin{equation}
  \begin{aligned}
    \sigma_{ij}^2 &\;=\;\frac{\tau^2}{d}\Big(u_j\,q_i+u_i\,q_j+u_i u_j\sum_{l=1}^{d} s_l^2\Big)+\epsilon ,\\
    q_i &\;=\;\sum_{l=1}^{d} s_l^2\,e_{il}^2 ,
  \end{aligned}
  \label{eq:edgevar}
\end{equation}
where $s_l$ is the $l$-th entry of $\mathbf{s}$ and $\epsilon$ is a small constant for numerical stability.
Every edge thus inherits the uncertainty of both regions it connects.
Substituting $u^{\mathrm{e}}_i$ for $u_i$ in \cref{eq:edgevar} gives the epistemic component $\sigma^2_{\mathrm{e},ij}$ of each edge, and the aleatoric component is the remainder $\sigma^2_{ij}-\sigma^2_{\mathrm{e},ij}$, so the two sum to the total.
Because training fits only the total variance, this split follows the evidential parameterization rather than separate supervision of each source.

\subsection{Training Objective}
\label{sec:training}
BGF minimizes the objective in \cref{eq:loss},
\begin{equation}
  \mathcal{L}=\mathcal{L}_{\mathrm{nll}}+\lambda_{\mathrm{corr}}\,\mathcal{L}_{\mathrm{corr}}+\lambda_{\mathrm{var}}\,\mathcal{L}_{\mathrm{var}} ,
  \label{eq:loss}
\end{equation}
which combines a heteroscedastic likelihood $\mathcal{L}_{\mathrm{nll}}$ (\cref{sec:nll}) with the two terms of the edge-population objective, $\mathcal{L}_{\mathrm{corr}}$ and $\mathcal{L}_{\mathrm{var}}$ (\cref{sec:edgeobj}), weighted by $\lambda_{\mathrm{corr}}$ and $\lambda_{\mathrm{var}}$.

\subsubsection{Heteroscedastic Likelihood}
\label{sec:nll}
The predicted mean and variance of every edge are fitted jointly by a heteroscedastic Gaussian negative log-likelihood~\cite{nix1994heteroscedastic}, defined in \cref{eq:nll},
\begin{equation}
  \mathcal{L}_{\mathrm{nll}}=\frac{1}{E}\sum_{i<j}\frac{1}{2}\!\left[\frac{(y_{ij}-\gamma_{ij})^2}{\sigma_{ij}^2}+\log\sigma_{ij}^2\right],
  \label{eq:nll}
\end{equation}
with $\gamma_{ij}$ and $\sigma_{ij}^2$ from \cref{eq:edge,eq:edgevar}.
This likelihood lets the model assign larger variances to edges that it cannot predict accurately.

\subsubsection{Edge-Population Objective}
\label{sec:edgeobj}
The likelihood is largely satisfied by predictions close to the population mean, which leaves individual differences unrewarded (C1).
The edge-population objective therefore operates across subjects.
For a minibatch $\mathcal{B}$, let $\tilde{\boldsymbol{\gamma}}_{ij},\tilde{\mathbf{y}}_{ij}\in\mathbb{R}^{|\mathcal{B}|}$ collect the predicted and target standardized weights of edge $(i,j)$ for the subjects in $\mathcal{B}$, each centered on its minibatch mean.
The first term, \cref{eq:corr}, drives the across-subject correlation of every edge toward one, following the diagonal term of~\cite{zbontar2021barlow},
\begin{equation}
  \begin{aligned}
    \mathcal{L}_{\mathrm{corr}} &\;=\;\frac{1}{E}\sum_{i<j}\Big(1-\operatorname{corr}\big(\tilde{\boldsymbol{\gamma}}_{ij},\tilde{\mathbf{y}}_{ij}\big)\Big)^{2},\\
    \operatorname{corr}(\mathbf{a},\mathbf{b}) &\;=\;\frac{\mathbf{a}^{\top}\mathbf{b}}{\lVert\mathbf{a}\rVert\,\lVert\mathbf{b}\rVert} ,
  \end{aligned}
  \label{eq:corr}
\end{equation}
Because correlation ignores the amplitude of this variation, the first term alone admits predictions that vary in the right direction but only marginally around the population mean.
The second term, \cref{eq:var}, prevents this collapse with a floor on the across-subject spread of each edge~\cite{bardes2022vicreg},
\begin{equation}
  \mathcal{L}_{\mathrm{var}}=\frac{1}{E}\sum_{i<j}\max\!\Big(0,\;\eta-\operatorname{sd}_{\mathcal{B}}\big(\gamma_{ij}\big)\Big),
  \label{eq:var}
\end{equation}
where $\operatorname{sd}_{\mathcal{B}}$ is the standard deviation over $\mathcal{B}$ and $\eta=1$ matches the unit scale of the standardized targets.
Together, the two terms preserve the inter-subject variation that makes the predicted graphs subject-specific.

\begin{table*}[t]
  \centering
  \caption{Main Results on Three Brain Atlas Granularities}\label{tab:main}
  \setlength{\tabcolsep}{5.6pt}
  \renewcommand{\arraystretch}{1.35}
  {\small
  \begin{tabular}{@{}l ccc | ccc | ccc || c | c | c @{}}
    \toprule
    \multirow{3}{*}{\textbf{Method}} & \multicolumn{9}{c||}{\textbf{Inter-subject agreement} (per edge, across subjects)} & \multicolumn{3}{c}{\textbf{Whole-connectome} (per subject)} \\
    \cmidrule(lr){2-10}\cmidrule(lr){11-13}
    & \multicolumn{3}{c|}{\textbf{Desikan--Killiany} ($84$)} & \multicolumn{3}{c|}{\textbf{AAL3} ($166$)} & \multicolumn{3}{c||}{\textbf{Schaefer} ($400$)} & DK & AAL3 & Schaefer \\
    \cmidrule(lr){2-4}\cmidrule(lr){5-7}\cmidrule(lr){8-10}\cmidrule(lr){11-13}
    & $\rho\uparrow$ & CCC\,$\uparrow$ & Fing.\,$\uparrow$ & $\rho\uparrow$ & CCC\,$\uparrow$ & Fing.\,$\uparrow$ & $\rho\uparrow$ & CCC\,$\uparrow$ & Fing.\,$\uparrow$ & $\rho\uparrow$ & $\rho\uparrow$ & $\rho\uparrow$ \\
    \midrule
    Population mean             & $0.000$ & $0.000$ & $0.006$ & $0.000$ & $0.000$ & $0.006$ & $0.000$ & $0.000$ & $0.006$ & $0.967$ & $0.964$ & $0.908$ \\
    MLP readout$^{\dagger}$      & $0.251$ & $0.162$ & $0.013$ & $0.204$ & $0.121$ & $0.019$ & $0.129$ & $0.068$ & $0.000$ & $0.964$ & $0.954$ & $0.904$ \\
    ViT readout$^{\dagger}$      & $0.228$ & $0.170$ & $0.013$ & $0.206$ & $0.152$ & $0.006$ & $0.139$ & $0.083$ & $0.013$ & $0.955$ & $0.937$ & $0.898$ \\
    RelationFormer$^{\dagger}$   & $0.279$ & $0.226$ & $0.071$ & $0.226$ & $0.178$ & $0.038$ & $0.166$ & $0.116$ & $0.006$ & $0.962$ & $0.957$ & $0.886$ \\
    \midrule
    \textbf{BGF (ours)}         & $\mathbf{0.430}$ & $\mathbf{0.386}$ & $\mathbf{0.795}$ & $\mathbf{0.368}$ & $\mathbf{0.323}$ & $\mathbf{0.840}$ & $\mathbf{0.320}$ & $\mathbf{0.267}$ & $\mathbf{0.782}$ & $\mathbf{0.972}$ & $\mathbf{0.967}$ & $\mathbf{0.916}$ \\
    \bottomrule
  \end{tabular}
  \par\vspace{1.5pt}{\footnotesize\raggedright Inter-subject agreement: per-edge Spearman $\rho$ and CCC across test subjects, and fingerprinting accuracy (Fing.; chance $=1/156\approx0.006$). Whole-connectome similarity: per-subject Spearman $\rho$ across edges.
  The population mean has no inter-subject variance, so its inter-subject $\rho$ and CCC are $0$ by construction; best values in \textbf{bold}.
  $^{\dagger}$Baselines share the frozen backbone, data split, targets, and parameter budget of BGF and differ only in the readout (\cref{sec:protocol}).\par}}
\end{table*}

\section{Experiments and Results}
\label{sec:experiments}

\subsection{Dataset and Ground-Truth Connectomes}
\label{sec:setup}
\noindent\textbf{Dataset and atlases.}
We use T1w and diffusion MRI of $1{,}040$ subjects from the Human Connectome Project Young Adult cohort~\cite{vanessen2013hcp}, acquired with informed consent under protocols approved by the Washington University Institutional Review Board; this study used only the de-identified public data.
Subjects are split by family into training ($728$), validation ($156$), and test ($156$) sets.
To assess BGF across parcellation granularities, we use three atlases: Desikan--Killiany (DK) with subcortical segmentation ($84$ regions)~\cite{desikan2006automated,fischl2002whole}, AAL3 ($166$)~\cite{rolls2020automated}, and Schaefer-400 ($400$)~\cite{schaefer2018local}.
The resulting graphs contain $3{,}486$, $13{,}695$, and $79{,}800$ edges, respectively.

\noindent\textbf{Ground-truth connectomes.}
\label{sec:data}
Diffusion data are corrected for susceptibility-induced distortions, eddy currents, and head motion and are denoised by a standard minimal-preprocessing pipeline~\cite{andersson2016eddy}.
Tractography is performed in MRtrix3~\cite{tournier2019mrtrix3}.
Fiber orientation distributions are estimated from multi-tissue response functions by multi-shell multi-tissue constrained spherical deconvolution (maximum harmonic order $8$)~\cite{jeurissen2014msmt}, followed by multi-tissue intensity normalization.
A five-tissue-type segmentation of the anatomical image defines the gray/white-matter interface (GMWMI).
From the GMWMI, $10$ million streamlines are generated with the probabilistic second-order integration over fiber orientation distributions (iFOD2) algorithm~\cite{tournier2010ifod2} under anatomically constrained tractography~\cite{smith2012act}, with backtracking, cropping at the GMWMI, lengths of $20$--$250\,\mathrm{mm}$, a maximum angle of $45^\circ$, and a fiber orientation cutoff of $0.05$.
SIFT2~\cite{smith2015sift2} then assigns each streamline $k$ a weight $w_k$ and yields a subject-specific proportionality coefficient $\mu$ that places subjects on a common scale.
Streamline endpoints are assigned to the regions of the subject's registered atlas within a $4\,\mathrm{mm}$ radial search, and the weight of edge $(i,j)$ is given by \cref{eq:edgeweight},
\begin{equation}
  g_{ij} \;=\; \mu \!\!\sum_{k\in\mathcal{S}_{ij}}\!\! w_k ,
  \label{eq:edgeweight}
\end{equation}
where $\mathcal{S}_{ij}$ is the set of streamlines connecting regions $i$ and $j$.
These weights are standardized per edge (\cref{sec:problem}) to form the regression targets.

\subsection{Evaluation Protocol and Baselines}
\label{sec:protocol}
\noindent\textbf{Metrics.}
We assess predicted connectomes on three axes: inter-subject agreement, whole-connectome similarity, and identifiability.
\emph{Inter-subject agreement} measures the recovery of individual differences.
For each edge, predicted and ground-truth weights are compared across the test subjects by Spearman's $\rho$ and Lin's concordance correlation coefficient (CCC), which are then averaged over edges.
The population mean is a constant predictor: it has no variance across subjects and therefore scores zero on this axis.
\emph{Whole-connectome similarity} instead works within each subject: it correlates the predicted and ground-truth weights across all edges.
The population mean already scores highly on this axis because most of the SC is shared across individuals, so we report it for reference only.
\emph{Identifiability} is measured by fingerprinting accuracy~\cite{finn2015fingerprint}: each predicted connectome is matched to all test ground-truth connectomes by Pearson correlation, and accuracy is the fraction matched to its own subject (chance $=1/156\approx0.006$).
Network topology is compared on seven nodal measures (node strength, nodal and local efficiency, clustering, betweenness, eigenvector centrality, and participation coefficient) and four global measures (global efficiency, modularity, transitivity, and total strength)~\cite{rubinov2010complex}.
Path lengths are inverse weights, clustering and transitivity are weighted~\cite{onnela2005intensity}, and the participation coefficient uses a Louvain partition of the mean ground-truth connectome.
Error analyses use the normalized mean absolute error, $\mathrm{nMAE}=\sum|\hat{g}_{ij}-g_{ij}|/\sum g_{ij}$, where both sums run over the evaluated edges and test subjects; normalizing by the total connectivity makes it comparable across atlases.

\noindent\textbf{Baselines.}
No prior method predicts the SC directly as a graph from a T1w image, so we construct several baselines for comparison.
The \emph{population mean} predicts the training-average connectome for every subject and thus provides a reference for individual-level prediction.
Three learned baselines share the frozen backbone, data split, targets, and parameter budget of BGF and differ only in the readout: a multilayer perceptron (MLP), an established vision transformer (ViT), and RelationFormer~\cite{shit2022relationformer}, an image-to-graph transformer with anonymous queries.
None of these baselines uses anatomical priors, which isolates the contribution of the anatomical design of BGF.
\Cref{tab:main} and the topology analysis cover all three atlases; the backbone comparison, region-size, uncertainty, ablation, and embedding analyses use AAL3.

\subsection{Implementation Details}
\label{sec:supp-impl}
Each T1w image is brain-extracted, resampled to a common $1\,\mathrm{mm}$ isotropic grid, and intensity-normalized within the brain mask, and the registered atlas is resampled to the same grid.
The atlases come from the HCP structural preprocessing (AAL3 and Schaefer-400 via the MNI-to-native warp, DK from FreeSurfer), so no diffusion data enter the model at inference.
Visual features are extracted by the frozen 3DINO backbone~\cite{xu2025medical3d}.
BGF has width $d=256$ with $3$ encoder and $4$ decoder layers and is trained for $1000$ epochs with AdamW (learning rate $10^{-4}$, batch size $8$) on a single NVIDIA H100 GPU, with $\lambda_{\mathrm{corr}}=\lambda_{\mathrm{var}}=0.5$.
The checkpoint with the highest validation CCC is retained, and the code and evaluation protocol will be released upon acceptance.

\subsection{Main Results on Three Atlas Granularities}
\label{sec:results}
\begin{table*}[t]
  \centering
  \caption{Recovery of Graph-Theoretical Measures by BGF}\label{tab:topology}
  \setlength{\tabcolsep}{4pt}
  \renewcommand{\arraystretch}{1.2}
  \begin{tabularx}{\textwidth}{@{}l *{6}{>{\centering\arraybackslash}X}@{}}
    \toprule
    & \multicolumn{2}{c}{\textbf{Desikan--Killiany} ($84$)} & \multicolumn{2}{c}{\textbf{AAL3} ($166$)} & \multicolumn{2}{c}{\textbf{Schaefer} ($400$)} \\
    \cmidrule(lr){2-3}\cmidrule(lr){4-5}\cmidrule(lr){6-7}
    \textbf{Graph measure} & Inter-subject & Whole-connectome & Inter-subject & Whole-connectome & Inter-subject & Whole-connectome \\
    \midrule
    \multicolumn{7}{@{}l}{\textit{Nodal measures}} \\
    \quad Node strength & $0.723$ & $0.984$ & $0.635$ & $0.990$ & $0.565$ & $0.826$ \\
    \quad Nodal efficiency & $0.761$ & $0.970$ & $0.686$ & $0.986$ & $0.717$ & $0.825$ \\
    \quad Local efficiency & $0.435$ & $0.942$ & $0.356$ & $0.968$ & $0.263$ & $0.854$ \\
    \quad Clustering coefficient & $0.470$ & $0.979$ & $0.393$ & $0.981$ & $0.270$ & $0.744$ \\
    \quad Betweenness centrality & $0.279$ & $0.907$ & $0.294$ & $0.891$ & $0.282$ & $0.682$ \\
    \quad Eigenvector centrality & $0.474$ & $0.983$ & $0.415$ & $0.987$ & $0.411$ & $0.722$ \\
    \quad Participation coefficient & $0.405$ & $0.949$ & $0.381$ & $0.945$ & $0.293$ & $0.935$ \\
    \addlinespace[3pt]
    \multicolumn{7}{@{}l}{\textit{Global measures}} \\
    \quad Global efficiency & $0.917$ & --- & $0.902$ & --- & $0.890$ & --- \\
    \quad Modularity $Q$ & $0.304$ & --- & $0.583$ & --- & $0.488$ & --- \\
    \quad Transitivity & $0.456$ & --- & $0.346$ & --- & $0.166$ & --- \\
    \quad Total strength & $0.938$ & --- & $0.918$ & --- & $0.908$ & --- \\
    \bottomrule
  \end{tabularx}
  \par\vspace{1.5pt}{\footnotesize\raggedright Spearman's $\rho$ between each measure on the predicted and ground-truth test connectomes, across subjects (inter-subject; averaged over regions for nodal measures) or across regions within each subject (whole-connectome; averaged over subjects); global measures have no whole-connectome score (---). Definitions in \cref{sec:protocol}.\par}
\end{table*}

\begin{table}[t]
  \centering
  \caption{Accuracy Versus Region Size (AAL3)}\label{tab:size-error}
  \setlength{\tabcolsep}{5pt}
  \renewcommand{\arraystretch}{1.2}
  \begin{tabular}{@{}l c ccc@{}}
    \toprule
    Stratum & Size (mm$^3$) & $\rho\uparrow$ & CCC\,$\uparrow$ & nMAE\,$\downarrow$ \\
    \midrule
    Q1 (smallest) & $292$    & $0.310$ & $0.260$ & $0.419$ \\
    Q2            & $2{,}192$  & $0.323$ & $0.281$ & $0.361$ \\
    Q3            & $7{,}166$  & $0.416$ & $0.375$ & $0.279$ \\
    Q4 (largest)  & $18{,}087$ & $0.452$ & $0.423$ & $0.228$ \\
    \midrule
    All           & $6{,}865$  & $0.368$ & $0.323$ & $0.271$ \\
    \bottomrule
  \end{tabular}
  \par\vspace{1.5pt}{\footnotesize\raggedright Regions are binned into volume quartiles, and each metric is computed on the subgraph induced by the regions of a stratum; \emph{All} denotes the full graph.\par}
\end{table}

\noindent\textbf{Accuracy and identifiability.}
\label{sec:main-results}
On all three atlases, BGF achieves the highest inter-subject agreement (\cref{tab:main}), exceeding the per-edge $\rho$ of the strongest baseline, RelationFormer, by $54\%$ on DK ($0.430$ vs.\ $0.279$) and by $93\%$ on Schaefer-400 ($0.320$ vs.\ $0.166$).
Because the learned baselines share the backbone, targets, and parameter budget of BGF, the margin arises from its readout design; the ablations (\cref{sec:ablation}) trace much of it to the anatomical encoding and atlas-masked attention.
The relative gain increases with granularity, which indicates that the anatomical priors matter most when regions are small and their image evidence is limited.
Beyond edge-wise agreement, we ask whether each predicted connectome is specific to its subject.
Baseline fingerprinting accuracy falls to chance as parcellations become finer, whereas BGF identifies $78$--$84\%$ of test subjects on every atlas.
Finer parcellations therefore reduce the precision of individual edges but not the subject specificity of the predicted graph.
Whole-connectome similarity illustrates why inter-subject agreement is required: the population mean reaches $0.967$ on DK without any individual information, and BGF is the only method that exceeds it on both axes.

\noindent\textbf{Network topology.}
\label{sec:topology}
\Cref{tab:topology} examines whether the predicted connectomes preserve the graph-theoretical measures of each subject.
Measures that aggregate many edges are recovered most faithfully.
Across atlases, global efficiency ($\rho=0.89$--$0.92$) and total strength ($0.91$--$0.94$) agree closely with the ground truth, and node strength and nodal efficiency reach $0.57$--$0.76$, well above the per-edge agreement of \cref{tab:main}.
Errors in individual edges therefore partly cancel when many edges are aggregated into one measure.
Measures that depend on local triangles or on shortest-path routing are recovered less accurately: local efficiency, clustering, transitivity, and betweenness lie between $0.17$ and $0.47$, and the segregation measures decline as parcellations become finer, which may reflect the greater sensitivity of local topology to errors in individual connections.
On the whole-connectome axis, all nodal measures reach $\rho\geq0.68$, so the spatial pattern of each measure across regions is preserved within every subject.

\noindent\textbf{Accuracy versus region size.}
\label{sec:size-error}
Larger regions receive more streamlines, so their ground-truth weights rest on more streamline evidence.
Across volume quartiles (\cref{tab:size-error}), $\rho$ increases monotonically from $0.310$ (Q1, smallest) to $0.452$ (Q4), CCC from $0.260$ to $0.423$, and nMAE decreases from $0.419$ to $0.228$ (volume--accuracy Spearman $r=0.38$).
The residual error is therefore tied to region size, which limits both the streamline evidence behind the targets and the image evidence available to each region; connections of small regions remain the hardest to predict from a T1w image.

\subsection{Qualitative Results}
\label{sec:qualitative}
\begin{figure}[t]
  \centering
  \begin{subfigure}[b]{0.49\linewidth}\centering
    \includegraphics[width=\linewidth]{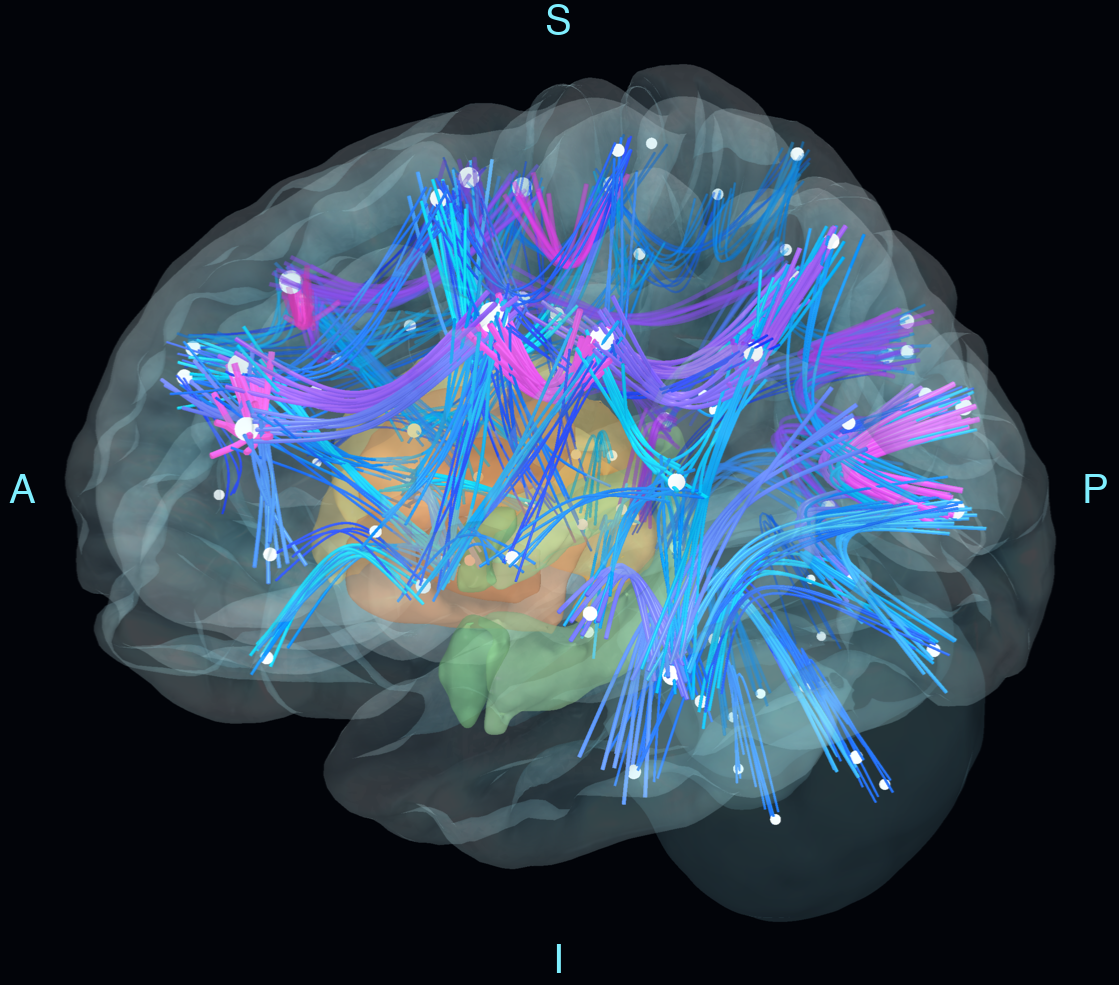}
    \caption{Tractography reference}\label{fig:sample-3dgt}
  \end{subfigure}\hfill
  \begin{subfigure}[b]{0.49\linewidth}\centering
    \includegraphics[width=\linewidth]{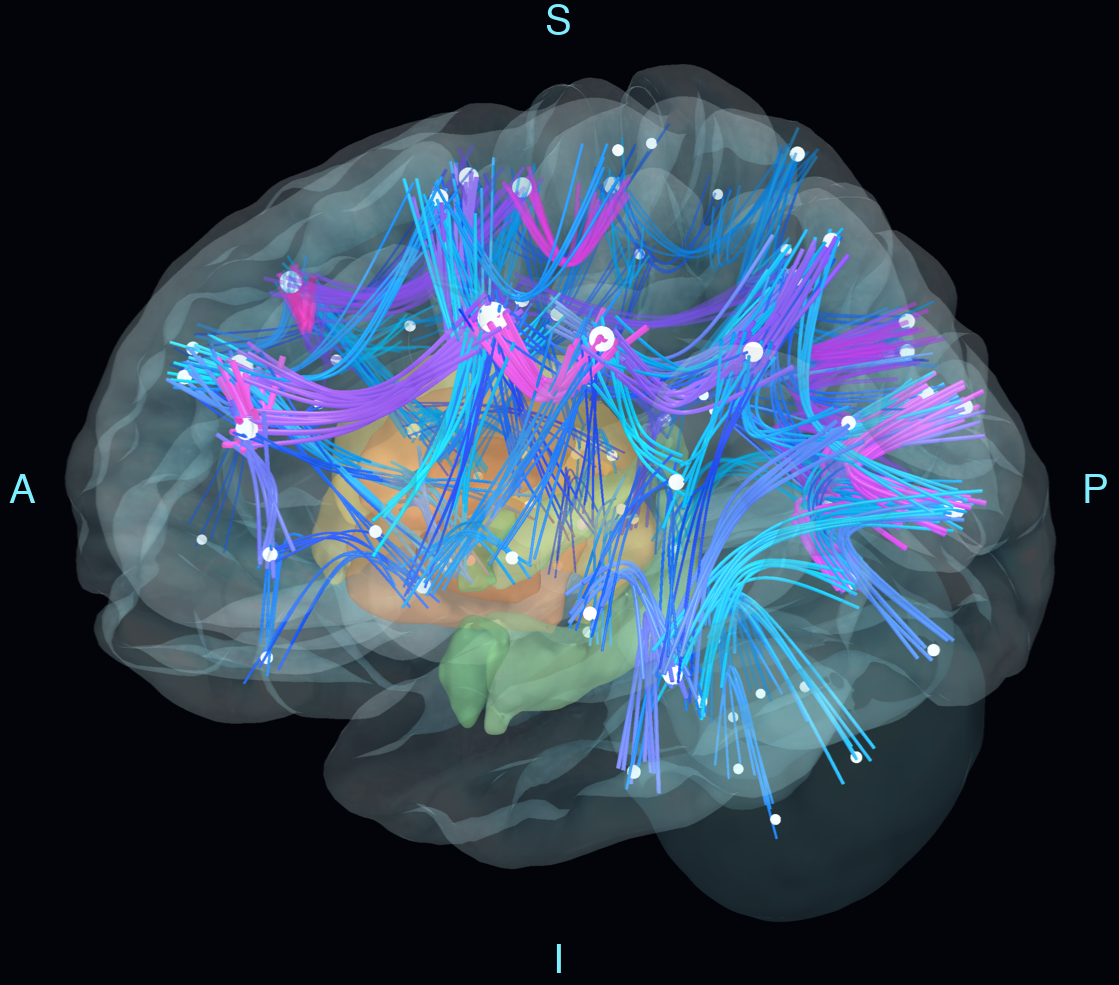}
    \caption{BGF prediction (T1w only)}\label{fig:sample-3dpred}
  \end{subfigure}
  \caption{\textbf{Predicted connectome of a test subject (AAL3).}
  The strongest $1\%$ of connections of (a) the tractography reference and (b) the BGF prediction; colour and thickness encode connection strength (left lateral view; A, anterior; P, posterior; S, superior; I, inferior). The curvature is for display only and does not depict streamlines.}
  \label{fig:sample}
\end{figure}

\noindent\textbf{Predicted connectome.}
\Cref{fig:sample} shows a test subject: the reference and predicted connectomes share $85\%$ of their strongest $1\%$ of connections (\cref{fig:sample-3dgt,fig:sample-3dpred}).

\begin{figure}[t]
  \centering
  \begin{minipage}{0.33\linewidth}\centering\includegraphics[width=\linewidth]{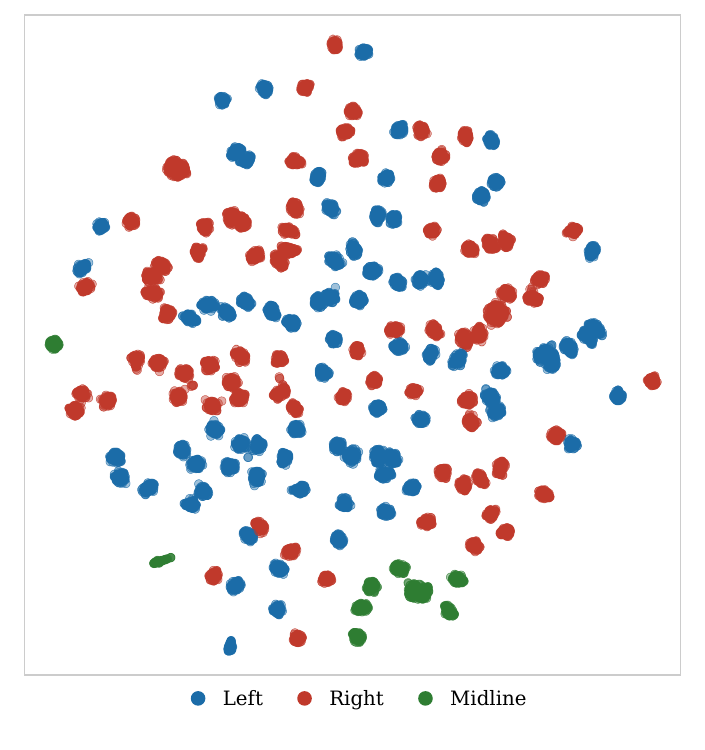}\\[-2pt]{\footnotesize (a) hemisphere}\end{minipage}\hspace{0.03\linewidth}%
  \begin{minipage}{0.33\linewidth}\centering\includegraphics[width=\linewidth]{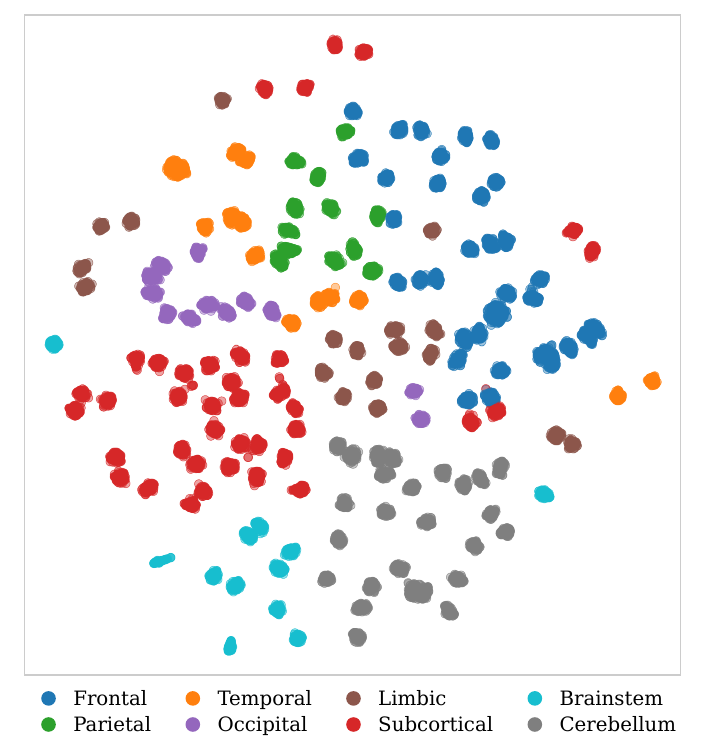}\\[-2pt]{\footnotesize (b) lobe}\end{minipage}
  \caption{\textbf{Region embeddings reflect anatomy.}
  t-SNE of the region embeddings (final decoder layer, test subjects), colored by (a) hemisphere and (b) lobe.}
  \label{fig:tsne}
\end{figure}

\noindent\textbf{Region embeddings.}
\label{sec:repr}
To examine what anatomy the model has learned to abstract in its region queries, we analyze the embeddings of the final decoder layer on the test set.
In a t-SNE projection (\cref{fig:tsne}), the embeddings separate by hemisphere and lobe, and within each lobe they form sub-clusters that gather the same region across subjects.
Linear probes trained on these embeddings classify hemisphere and lobe with an accuracy of $1.00$ (chance: $0.47$ and $0.23$), same-region retrieval exceeds $0.9$ mAP against $0.006$ at chance, and the silhouette score is $0.323$.
The embeddings therefore capture anatomy at several levels (hemisphere, lobe, and individual region) consistently across subjects, showing that the model has learned to abstract brain anatomy in its internal representations, as the anatomical query design intends.

\subsection{Uncertainty Analysis}
\label{sec:unc-analysis}
\begin{table}[t]
  \centering
  \caption{Uncertainty-Guided Selective Prediction (AAL3)}\label{tab:selective}
  \setlength{\tabcolsep}{4pt}
  \renewcommand{\arraystretch}{1.2}
  \begin{tabular}{@{}l cccc | c@{}}
    \toprule
    & \multicolumn{4}{c|}{Error reduction (\%)\,$\uparrow$} & \\
    \cmidrule(lr){2-5}
    Abstention rule & $90$ & $75$ & $50$ & $25$ & AURC\,$\downarrow$ \\
    \midrule
    Random                & $0.0$ & $0.0$ & $0.0$ & $0.0$ & $0.667$ \\
    \textbf{Total unc.\ (ours)} & $\mathbf{6.4}$ & $\mathbf{12.1}$ & $\mathbf{20.5}$ & $\mathbf{32.0}$ & $\mathbf{0.515}$ \\
    \textit{Oracle}       & \textit{26.5} & \textit{46.1} & \textit{69.1} & \textit{87.4} & \textit{0.250} \\
    \bottomrule
  \end{tabular}
  \par\vspace{1.5pt}{\footnotesize\raggedright Test edges are ranked by predicted total uncertainty and the least confident are withheld; cells give the nMAE reduction at each coverage (\% of edges retained) relative to full coverage. \textsc{Random}: mean of $10$ random orderings; \textit{Oracle}: ranking by true error; AURC: area under the risk--coverage curve.\par}
\end{table}

\begin{figure}[t]
  \centering
  \begin{subfigure}[b]{\linewidth}\centering
    \includegraphics[width=0.93\linewidth]{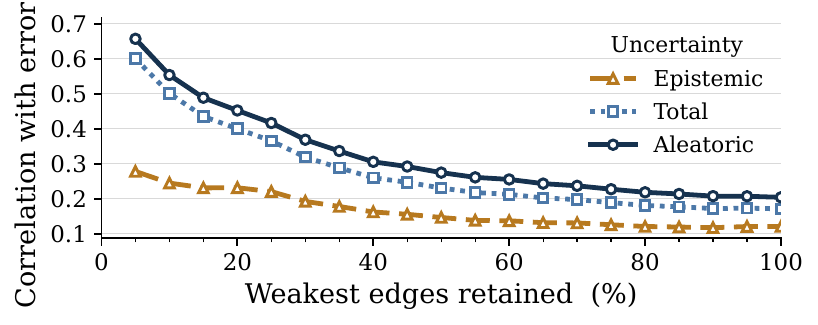}
    \caption{}\label{fig:unc-error}
  \end{subfigure}\\[1pt]
  \begin{subfigure}[b]{\linewidth}\centering
    \includegraphics[width=0.88\linewidth]{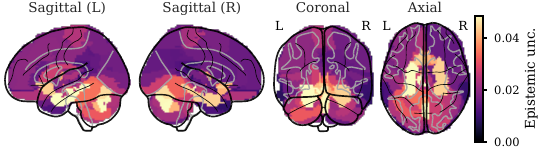}
    \caption{}\label{fig:epi-brain}
  \end{subfigure}
  \caption{\textbf{Uncertainty analysis.}
  (a) Spearman correlation between each uncertainty component and the per-edge absolute error versus the fraction of weakest edges retained (test set); aleatoric uncertainty is the total minus the propagated epistemic variance.
  (b) Mean per-region epistemic uncertainty (test set), highest in small brainstem nuclei, the cerebellar vermis, and medial temporal regions, and lowest in the lateral temporal cortex.}
  \label{fig:uncertainty}
\end{figure}

\Cref{fig:unc-error} relates the two uncertainty components of \cref{sec:uncertainty} to the held-out error.
The parameterized aleatoric component correlates with the error on the weakest edges ($\rho\approx0.66$ for the weakest $5\%$).
These connections rest on few streamlines, so their tractography targets are the noisiest, which is the error the aleatoric term is meant to capture; as stronger, better-sampled connections are included, this association weakens.
The epistemic component correlates more weakly.
Regions with high epistemic scores include several deep and small structures (\cref{fig:epi-brain}).
These associations describe the learned scores, not a validated decomposition of error sources.

The uncertainty is also actionable (\cref{tab:selective}).
Withholding the most uncertain half of the edges reduces nMAE by $20.5\%$, compared with $0\%$ for random abstention and $69.1\%$ for an oracle that ranks edges by their true error.
Because the ranking relies only on the predicted uncertainty, no ground truth is required at test time.

\subsection{Ablation Studies}
\label{sec:ablation}
\noindent\textbf{Components.}
\Cref{tab:ablation} removes one component at a time on AAL3.
The anatomical positional encoding has the largest effect: without it, $\rho$ is $20\%$ lower and fingerprinting accuracy falls from $84.0\%$ to $16.7\%$, because anonymous queries cannot bind subject-specific structure to named regions.
Replacing atlas-masked with unrestricted cross-attention also lowers $\rho$ by $12\%$, which suggests that restricting each query to its region's territory helps ground the prediction in that region's anatomy.
In contrast, the relation token and the edge-population objective mainly affect identifiability, reducing fingerprinting accuracy to $44.9\%$ and $71.8\%$, respectively.
This pattern is consistent with the relation token setting a subject-dependent weighting of embedding dimensions in the edge decoder, and with the edge-population objective being the only loss term that compares predictions across subjects, whereas the likelihood term alone is satisfied by predictions near the population mean.
Finally, removing the evidential head leaves accuracy essentially unchanged, so the uncertainty estimates come at no cost in accuracy.

\begin{table}[t]
  \centering
  \caption{Ablation of BGF Components (AAL3)}\label{tab:ablation}
  \setlength{\tabcolsep}{4pt}
  \renewcommand{\arraystretch}{1.2}
  \begin{tabular}{@{}l ccc@{}}
    \toprule
    Variant & $\rho\uparrow$ & CCC\,$\uparrow$ & Fing.\,$\uparrow$ \\
    \midrule
    \textbf{Full BGF}      & $\mathbf{0.368}$ & $\mathbf{0.323}$ & $\mathbf{0.840}$ \\
    \midrule
    $-$ anatomical positional encoding & $0.293$ & $0.255$ & $0.167$ \\
    $-$ atlas-masked cross-attention   & $0.325$ & $0.290$ & $0.756$ \\
    $-$ relation token                 & $0.346$ & $0.275$ & $0.449$ \\
    $-$ evidential uncertainty head    & $0.363$ & $0.327$ & $0.833$ \\
    $-$ edge-population objective      & $0.359$ & $0.299$ & $0.718$ \\
    \bottomrule
  \end{tabular}
  \par\vspace{1.5pt}{\footnotesize\raggedright Atlas-masked cross-attention is replaced by unrestricted cross-attention, and the evidential head by a point prediction. Fing.: fingerprinting accuracy.\par}
\end{table}

\noindent\textbf{Anatomical encoding fields.}
\Cref{tab:pe-ablation} removes one field of the anatomical positional encoding at a time.
Volume is the most informative field: without it, fingerprinting accuracy falls to $26.9\%$ and $\rho$ is $11\%$ lower, consistent with region size governing the streamline evidence of each edge.
Removing the identity, hemisphere, or centroid reduces fingerprinting accuracy by $2$--$6$ percentage points, and the centroid contributes least.
Of the two fields measured in each subject's registered atlas, volume matters far more than centroid, which suggests that the encoding passes individual morphology to the queries mainly through region size.

\begin{table}[t]
  \centering
  \caption{Ablation of the Anatomical Encoding Fields (AAL3)}\label{tab:pe-ablation}
  \setlength{\tabcolsep}{4pt}
  \renewcommand{\arraystretch}{1.2}
  \begin{tabular}{@{}l ccc@{}}
    \toprule
    Anatomical encoding & $\rho\uparrow$ & CCC\,$\uparrow$ & Fing.\,$\uparrow$ \\
    \midrule
    \textbf{All fields}   & $\mathbf{0.368}$ & $\mathbf{0.323}$ & $\mathbf{0.840}$ \\
    \midrule
    $-$ identity          & $0.354$ & $0.313$ & $0.788$ \\
    $-$ hemisphere        & $0.357$ & $0.315$ & $0.782$ \\
    $-$ centroid          & $0.363$ & $0.321$ & $0.821$ \\
    $-$ volume            & $0.326$ & $0.277$ & $0.269$ \\
    \midrule
    No anatomical encoding & $0.293$ & $0.255$ & $0.167$ \\
    \bottomrule
  \end{tabular}
  \par\vspace{1.5pt}{\footnotesize\raggedright Each field of the anatomical positional encoding is removed in turn; the last row removes the encoding entirely. Fing.: fingerprinting accuracy.\par}
\end{table}

\begin{table}[t]
  \centering
  \caption{Comparison of Frozen Feature-Extraction Backbones (AAL3)}\label{tab:backbone}
  \setlength{\tabcolsep}{5pt}
  \renewcommand{\arraystretch}{1.2}
  \begin{tabular}{@{}l ccc@{}}
    \toprule
    Frozen backbone & $\rho\uparrow$ & CCC\,$\uparrow$ & Fing.\,$\uparrow$ \\
    \midrule
    MedicalNet~\cite{chen2019med3d}      & $0.269$ & $0.233$ & $0.404$ \\
    BrainSegFounder~\cite{cox2024brainsegfounder} & $0.246$ & $0.223$ & $0.519$ \\
    BrainIAC~\cite{tak2026brainmri}        & $0.256$ & $0.229$ & $0.500$ \\
    \midrule
    \textbf{3DINO (used in BGF)}~\cite{xu2025medical3d} & $\mathbf{0.368}$ & $\mathbf{0.323}$ & $\mathbf{0.840}$ \\
    \bottomrule
  \end{tabular}
  \par\vspace{1.5pt}{\footnotesize\raggedright Only the frozen encoder is replaced; the decoder, data split, and training recipe are identical. Metrics are defined as in \cref{tab:main}; best values in \textbf{bold}.\par}
\end{table}

\noindent\textbf{Choice of backbone.}
\label{sec:backbone}
\Cref{tab:backbone} replaces the frozen encoder while keeping the decoder and training fixed.
3DINO yields the best results, with a $37\%$ higher $\rho$ and a $62\%$ higher fingerprinting accuracy than the best alternative.
The alternatives, which include two encoders pretrained on brain MRI, lie within $0.023$ of one another in $\rho$, so brain-specific pretraining alone does not explain the gap.
Every alternative still outperforms the strongest baseline of \cref{tab:main}, which confirms that the gains of BGF arise primarily from its decoder.

\section{Discussion}
\label{sec:discussion}

\noindent\textbf{What a T1w image can and cannot reveal.}
This study shows that a routinely acquired T1w image carries enough information to predict an individual's structural connectome.
Two results make this case.
First, the predicted connectomes are subject-specific: they identify most held-out subjects on every atlas, whereas the matched baselines lose this ability as parcellations become finer (\cref{tab:main}).
Second, the network organization that connectome studies analyze is preserved: integration measures such as global efficiency and total strength closely track their tractography-derived values (\cref{tab:topology}).
Per-connection agreement is more modest, as expected: a T1w image captures tissue morphology and anatomical boundaries, which inform white-matter pathways only indirectly~\cite{gong2012convergence}, and the tractography reference is itself an imperfect estimate of the SC, with false-positive and missed connections~\cite{thomas2014anatomical,maierhein2017challenge} that concentrate on weak connections.
These are also the connections to which BGF assigns the highest aleatoric uncertainty, so the model identifies its least certain predictions without access to ground truth.

\noindent\textbf{Clinical implications.}
In cohorts or retrospective datasets without usable dMRI, BGF provides an individual SC estimate from a T1w image that is already part of nearly every protocol, in a single forward pass and without tractography.
Its per-edge uncertainty adds a safeguard that standard tractography pipelines do not provide: low-confidence connections can be flagged or withheld before downstream analysis, which lowers the error of the retained connections without access to ground truth (\cref{tab:selective}).
Because network-level measures are recovered most faithfully, BGF is particularly suited to the integration analyses commonly used in clinical connectome studies.
BGF complements dMRI tractography, which remains the reference wherever suitable diffusion data exist.

\noindent\textbf{Limitations and future work.}
This study establishes the feasibility of predicting individual structural connectomes from T1w MRI at three parcellation scales in healthy young adults scanned with one protocol.
The natural next step is to test whether BGF reproduces connectome biomarkers across populations, ages, and sites, including disease-related alterations.
Higher-resolution encoders may further sharpen the prediction of small regions, which currently occupy few image tokens.

\section{Conclusion}
\label{sec:conclusion}

This work introduced T1w-to-SC prediction, the inference of an individual's structural connectome directly from a single T1-weighted image, and argued that the SC should be predicted as a graph, with an uncertainty estimate for every connection.
BrainGraphFormer realizes this formulation by assigning each atlas region a query token that carries anatomical priors, restricting its attention to the region's territory, predicting every edge with a bilinear decoder, and estimating the uncertainty of each edge with an evidential head.
Across three atlases, BGF outperformed matched baselines, identified held-out subjects from their predicted connectomes alone, and flagged uncertain connections without access to ground truth.
These results indicate that routinely acquired T1w MRI carries recoverable, subject-specific connectivity information. Once validated in clinical populations, this information could extend individual connectome analysis to the many cohorts and archives in which dMRI is unavailable or unusable.

\section*{Acknowledgment}
Data were provided by the Human Connectome Project, WU-Minn Consortium (Principal Investigators: David Van Essen and Kamil Ugurbil; 1U54MH091657) funded by the 16 NIH Institutes and Centers that support the NIH Blueprint for Neuroscience Research; and by the McDonnell Center for Systems Neuroscience at Washington University.
Claude (Anthropic) was used for language editing throughout the manuscript and to assist with the rendering code for \cref{fig:sample}; the authors designed the study and verified all content.

\bibliographystyle{IEEEtran}
\bibliography{main}

\end{document}